\documentclass[journal,10pt]{IEEEtran}
\usepackage{amsmath,amssymb}
\usepackage{graphicx}
\usepackage{booktabs}
\usepackage{cite}
\usepackage{url}

\usepackage{float}
\usepackage{placeins}
\usepackage{capt-of}

\usepackage[
  colorlinks=true,
  linkcolor=blue,
  citecolor=blue,
  urlcolor=black
]{hyperref}

\usepackage[all]{hypcap}

\makeatletter
\@ifundefined{captionof}{\usepackage{capt-of}}{}
\makeatother

\begin{document}
\raggedbottom

% \title{LiteScenePhys:Fine-Grained Part Material Grounding and Single-View Mass Estimation via Compact Vision-Language Models}

\title{LiteScenePhys: Fine-Grained Material Recognition from a  Real Indoor Image with a Lightweight Vision-Language Model}

\author{Yuling Huang, Chen Yang, Tanglong Feng, Jinbao Wang}

\IEEEaftertitletext{%
    \vspace{2pt}%
    \begin{minipage}{\textwidth}
        \centering

        \includegraphics[width=\textwidth]{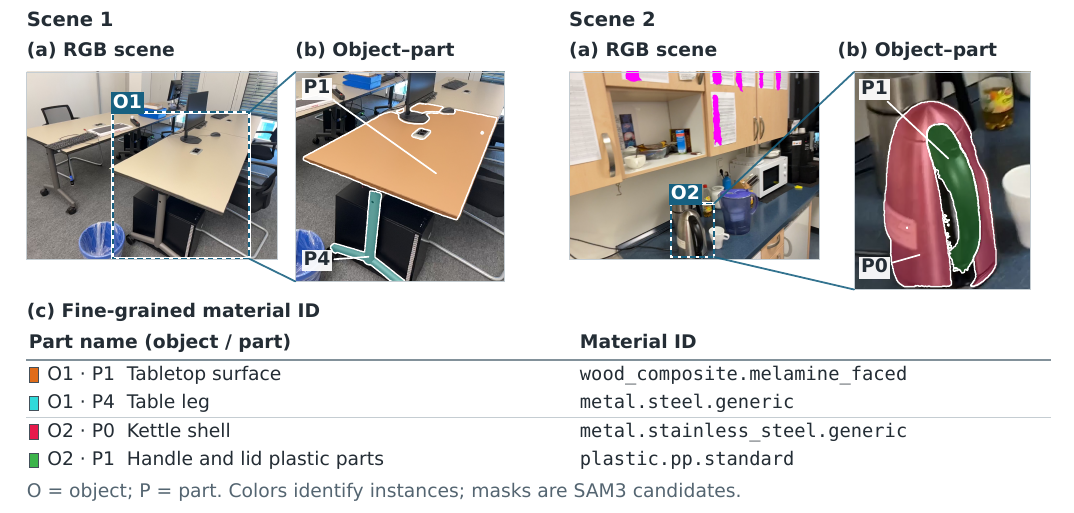}

        \captionof{figure}{%
           Examples of ScenePart-MP annotations. (a) RGB images of real scenes with object projection boxes. (b) Enlarged views of the selected visible part regions. (c) Corresponding part names and fine-grained material IDs. The dataset contains 12 material families and 48 fine-grained material IDs. Colors distinguish part instances. The displayed part regions are selected SAM3 candidates.
        }

        \label{fig:scenpart_annotation}
    \end{minipage}%
    \par\vspace{0.5\baselineskip}%
}

\maketitle

\begin{abstract}
Object material prediction is a key task in visual scene understanding and embodied intelligence, underpinning downstream applications such as robotic manipulation and physical interaction. However, real-world objects are typically composed of multi-material parts; existing single-view methods are not only confined to coarse-grained classification without fine-grained object–part hierarchical representations, but also rely on large-scale or proprietary models that hinder lightweight local deployment. To address these issues, we propose LiteScenePhys, a lightweight framework, and construct ScenePart-MP (Scene-level Part Material Properties Dataset), a 2D indoor dataset that maps visible object parts to fine-grained materials and traceable mechanical reference properties (density, Young's modulus, and Poisson's ratio). Specifically, by fine-tuning Qwen3-VL-2B for this task, our approach grounds visible parts into an explicit object–part hierarchy. Experiments demonstrate that this lightweight model surpasses mainstream proprietary large models in part-level fine-grained material recognition, providing an efficient, locally deployable, and general-purpose solution for visual physical property understanding.
\end{abstract}


\section{Introduction}
\label{sec:introduction}

With the rapid development of embodied AI and robotic manipulation, vision systems need to understand not only what objects are and where they are located, but also their physical properties. Without accurate perception of physical cues such as material composition, robots may adopt improper grasping strategies, and virtual interactions may suffer from physical distortion. In real indoor environments, most objects consist of parts made of different materials (e.g., a wooden tabletop and steel-tube legs). Therefore, reliably inferring materials and physical properties from visual observations has become an important problem in scene understanding.

In recent years, visual material recognition and physical property estimation have made steady progress, laying a foundation for understanding object materials and physical characteristics from images. However, directly applying existing methods to a single real indoor image still faces two major challenges. On the one hand, existing methods mostly produce broad categories or unconstrained textual descriptions, lacking a structured representation organized along an object--part hierarchy. On the other hand, many approaches rely on large-scale models or closed-source large-model APIs, leading to high computational and API costs, slow inference, difficulty in local deployment, and limited flexibility for reuse across tasks.

To address these challenges, we propose LiteScenePhys, a lightweight method that applies task-specific fine-tuning to Qwen3-VL-2B. Using objects and their visible parts in a scene as organizational units, it generates structured outputs containing objects, parts, and standardized fine-grained materials. Alongside this, we construct ScenePart-MP, a 2D scene dataset that provides reliable annotations for part-level material recognition. Experimental results show that the task-fine-tuned 2B model achieves strong performance on fine-grained part-level material recognition in real indoor scenes, outperforming several mainstream closed-source large models. The main contributions of this work are as follows:

\begin{enumerate}
    \item We propose LiteScenePhys, a framework tailored to single real indoor RGB images that establishes a clear object--visible-part hierarchy and integrates fine-grained standardized material recognition into a unified structured output.

    \item We construct the ScenePart-MP dataset, which provides hierarchical annotations of objects, visible parts, and fine-grained materials in real indoor scenes, supporting research on 2D part-level material recognition and physical properties. Fig.~\ref{fig:scenpart_annotation} shows representative annotations.

    \item We perform task-specific fine-tuning on Qwen3-VL-2B to achieve lightweight, locally deployable fine-grained part-level material recognition. Comparative experiments against open-source and closed-source models of different scales demonstrate its strong recognition performance and practical potential.
\end{enumerate}

\section{Related Work}
\label{sec:related}

\subsection{Visual Material Recognition and Fine-Grained Taxonomy}

MINC~\cite{minc2015} and DMS~\cite{dms2022} provide real-scene material annotations for classification and dense segmentation. Matador~\cite{beveridge2025hierarchical} uses a graph attention network and a physically motivated material hierarchy. It also compiles reference ranges for properties such as density and Young's modulus.

Linking human-verified material identities of visible parts to a catalog of reference density, Young's modulus, and Poisson's ratio ($\rho$, $E$, and $\nu$) remains underexplored.

\subsection{Visual Physical Property Estimation}

\subsubsection{Multi-View 3D Physical Modeling and Scene Reconstruction}

NeRF2Physics~\cite{nerf2physics2024} uses language features and candidate materials to estimate 3D properties such as density and friction. PUGS~\cite{pugs2025} uses 3D Gaussians and volume integration to estimate properties and mass.

GaussianProperty~\cite{gaussianproperty2025} combines SAM and GPT-4V to map multi-view material predictions to 3D Gaussians. GS2Physics~\cite{gs2physics2026} uses semantic region features for property segmentation. PhysGS~\cite{physgs2026} applies Bayesian inference to fuse observations and model uncertainty.

VoMP~\cite{vomp2026} predicts interior material properties from multi-view voxel features, and PIXIE~\cite{pixie2025} learns 3D visual-to-physical mappings on PIXIEVERSE. Phys4DGen~\cite{lin2025phys4dgen} assigns properties to surfaces and interiors for 4D generation.

\subsubsection{Single-Image Physical Property Reasoning}

Image2Mass~\cite{image2mass2017} uses images, object dimensions, and estimated shapes to predict mass. SiPhy~\cite{siphy2026} combines depth-aware pseudo-voxels, VLM-proposed materials, and part features to estimate local properties and object mass.

SnapPhysics~\cite{snapphysics2026} recovers multi-object geometry and infers mass, center of gravity, and contact friction. PhysVGGT~\cite{physvggt2026} predicts dense physical-property maps and object mass from one image. Our work links visible parts to catalog reference properties and transfers material-trained representations to single-view mass estimation.

\subsection{Object-Part Grounding and Structured Multimodal Reasoning}

Scene graphs model object relations through message passing~\cite{xu2017scenegraph} or open-vocabulary generation~\cite{li2024pixelsgraphs}. PartNet~\cite{partnet2019} provides hierarchical 3D part annotations. Sun et al.~\cite{sun2023vlpart} and OV-PARTS~\cite{ovparts2023} study open-vocabulary part segmentation.

Grounded SAM~\cite{groundedsam2024} combines detection and segmentation. SAM 2~\cite{sam22025} extends promptable segmentation to video, and SAM 3~\cite{carion2026sam3} supports text and visual prompts. Qwen3-VL~\cite{qwen3vl2025} supports visual grounding and structured text generation.

ScanNet++~\cite{scannetpp2023} provides indoor images and semantic annotations for scene understanding. We use these data for part-level material recognition.

\section{Method}
\label{sec:method}

\begin{figure*}[!t]
    \centering
    \includegraphics[
        width=\textwidth,
        trim={0cm 2cm 0cm 2cm},
        clip
    ]{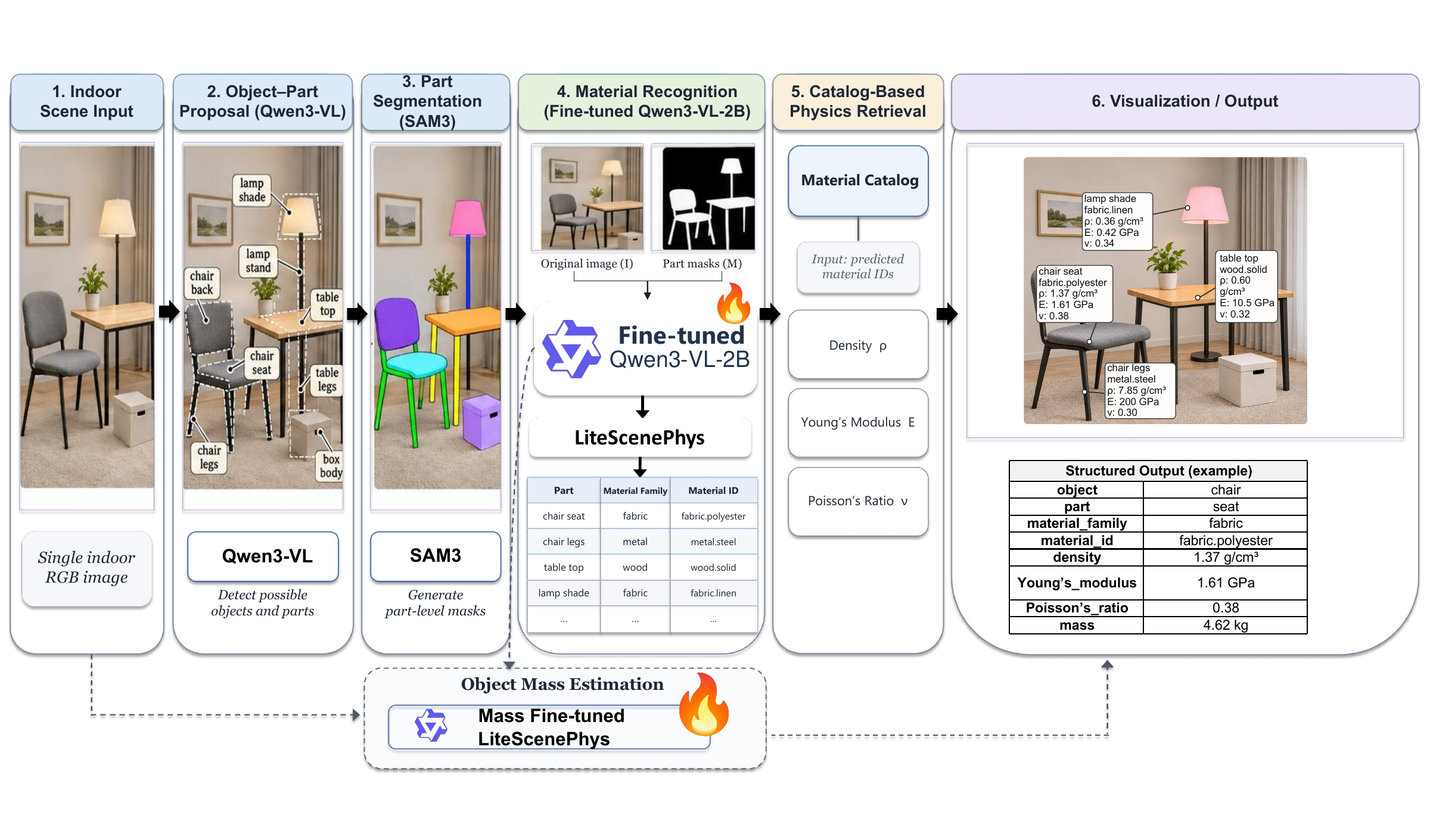}
    \caption{Overview of the image-based material-understanding workflow. The material-recognition and mass-estimation experiments use the task-specific inputs and models described in the text.}
    \label{fig:vgl_pipeline}
\end{figure*}

LiteScenePhys uses Qwen3-VL-2B~\cite{qwen3vl2025} for part-level material recognition and object mass estimation, as shown in Fig.~\ref{fig:vgl_pipeline}. The material branch predicts a material identifier for each supplied part region. It then retrieves reference properties from a material catalog. The mass branch directly regresses whole-object mass from a single image. The branches use separate task adapters. During mass training, a material adapter provides initialization and material samples are used for replay.

\subsection{Overview and Problem Formulation}
\label{subsec:lsp_overview}

We organize material predictions by scene, object, and part. For material analysis, LiteScenePhys takes a single RGB scene image $I$ as input. The framework uses Qwen3-VL to propose objects and their visible parts, followed by SAM3 to generate candidate part masks. For each part $b_{ij}$ of object $o_i$, it constructs a color-coded part map $P$, a target part description $q_{ij}$, and a color legend $\Lambda$. These internally constructed conditions, together with predefined candidate material labels $C_{\mathrm{label}}$, are provided to the material recognition module.

The part map uses distinct colors to identify candidate part regions, while the target description and color legend establish their object–part associations. The material recognition module processes one target part per inference call, and the framework aggregates the predictions according to their object and part indices.

Mass estimation takes a single object RGB image $I_o$ and a fixed text query. The two branches run separately at inference. The material branch outputs part materials and catalog reference properties, while the mass branch outputs whole-object mass.

\subsection{Part-level material recognition}
\label{subsec:lsp_material}

The material recognition module receives the RGB scene image and internally constructed part-level conditions, including a color-coded part map and structured text. The RGB image provides visual appearance and scene context, while the part map and target description specify the region to be classified. The structured text defines the object–part associations, color legend, candidate material labels, and required output format.

Let $\theta_0$ denote the frozen base model parameters and $\theta_{\mathrm{part}}$ the parameters of the part material adapter. The predicted material for a target part is
\begin{equation}
\label{eq:lsp_part_prediction}
\begin{aligned}
\hat c_{ij}
&=f_{\mathrm{part}}\bigl(I,P,q_{ij},\Lambda,\mathcal C_{\mathrm{label}};\\
&\qquad\qquad\theta_0,\theta_{\mathrm{part}}\bigr),
\end{aligned}
\end{equation}
where $\hat c_{ij}$ is the generated Material ID. The model returns the object index, part index, and Material ID in a structured response. The system then groups the predictions under their corresponding objects.

We fine-tune the material model using QLoRA on the training split of ScenePart-MP. The quantized base model remains frozen, while the low-rank adapter parameters in the language model are updated. The model learns the supervised responses using autoregressive cross-entropy:
\begin{equation}
\label{eq:lsp_material_loss}
\begin{aligned}
\mathcal L_{\mathrm{mat}}
&=-\frac{1}{|\Omega|}\sum_{(b,t)\in\Omega}\\
&\quad\log p_{\theta_0,\theta_{\mathrm{part}}}
\left(s_{b,t}\mid s_{b,<t},x_b\right),
\end{aligned}
\end{equation}
where $x_b$ is the multimodal prompt for sample $b$, $s_{b,t}$ is the response token at position $t$, and $s_{b,<t}$ denotes the preceding response tokens. The set $\Omega$ contains the supervised positions. The loss covers the response structure, indices, and Material ID. To address class imbalance, we repeat existing training samples from less frequent material classes.

\subsection{Material catalog and reference properties}
\label{subsec:lsp_catalog}

The material catalog maps fine-grained Material IDs to material families, density, Young's modulus, and Poisson's ratio. For a valid prediction $\hat c_{ij}$, the family and reference properties are retrieved as
\begin{equation}
\label{eq:lsp_catalog_lookup}
\begin{aligned}
\hat a_{ij}&=\mathcal T_{\mathrm{fam}}(\hat c_{ij}),\\
\hat{\mathbf p}_{ij}&=\mathcal T_{\mathrm{prop}}(\hat c_{ij})\\
&=(\rho^{\mathrm{nom}},E^{\mathrm{nom}},\nu^{\mathrm{nom}}),
\end{aligned}
\end{equation}
where $\mathcal T_{\mathrm{fam}}$ and $\mathcal T_{\mathrm{prop}}$ are the family and property lookup functions. The symbols $\rho$, $E$, and $\nu$ denote density, Young's modulus, and Poisson's ratio, respectively. The catalog stores a reference interval and a representative value for each property. The superscript $\mathrm{nom}$ denotes the representative value.

Each output record uses the part index to associate the supplied region with its predicted material and catalog properties. These values describe the reference properties of the selected material entry.

\subsection{Single-view object mass estimation}
\label{subsec:lsp_mass}

The mass branch takes an object image $I_o$ and a fixed query $t_m$. The vision-language backbone produces a sequence of multimodal hidden states $H$. Let $a_t$ be the attention mask at position $t$. We use the hidden state at the last non-padding prompt position as the mass representation:
\begin{equation}
\label{eq:lsp_prompt_state}
t^*=\max\{t\mid a_t=1\},\qquad
\mathbf h=H_{t^*}.
\end{equation}

The mass regression head $g_\phi$ consists of layer normalization, a linear layer, GELU, dropout, and a final linear layer. It predicts log mass, which is converted to mass through exponentiation:
\begin{equation}
\label{eq:lsp_log_mass}
\begin{aligned}
\hat y&=g_\phi(\mathbf h),\\
y&=\ln\!\left(\frac{m}{1\,\mathrm{kg}}\right),\\
\hat m&=\exp(\hat y)\cdot1\,\mathrm{kg},
\end{aligned}
\end{equation}
where $m$ is the ground-truth mass, and $y$ and $\hat y$ are the ground-truth and predicted log masses. Exponentiation ensures that the predicted mass is positive.

The mass branch is trained on the ABO training split using Smooth L1 loss in log-mass space:
\begin{equation}
\label{eq:lsp_mass_loss}
\mathcal L_{\mathrm{mass}}
=\frac{1}{N}\sum_{i=1}^{N}
\operatorname{SmoothL1}_{\beta}(\hat y_i-y_i),
\end{equation}
where $N$ is the batch size and $\beta$ is the threshold between the quadratic and linear regions of the loss.

\subsection{Two-stage training with material replay}
\label{subsec:lsp_two_stage}

The mass branch is initialized from a separate material adapter trained on ScenePart-MP. This adapter takes an object and its supplied parts as input. It generates a material family and Material ID for each part. It is trained separately from the single-part material adapter in Section~\ref{subsec:lsp_material}.

In Phase A, we freeze the base model and material adapter. We train the new regression head on ABO mass samples. The head learns to map the existing multimodal representation to log mass.

In Phase B, training continues from the Phase A model. The language model's LoRA parameters and the mass regression head are updated together, while the base model remains frozen. Each mass microbatch is paired with a material sample from ScenePart-MP. The mass samples provide the regression loss, and the material samples provide a cross-entropy loss for structured responses covering multiple parts. The joint objective is
\begin{equation}
\label{eq:lsp_phase_b}
\mathcal L_{\mathrm B}
=\mathcal L_{\mathrm{mass}}
+\lambda_{\mathrm{replay}}\mathcal L_{\mathrm{replay}},
\end{equation}
where $\mathcal L_{\mathrm{replay}}$ is the material replay loss and $\lambda_{\mathrm{replay}}$ is its weight. The mass loss updates both the regression head and the adapter. The replay loss updates the adapter through the language generation path. After training, the mass branch predicts mass from an object image and query. Part-level material recognition continues to use its separately trained adapter.
\section{Experimental Setup}
\label{sec:experiments}

\subsection{Data}

\subsubsection{ScenePart-MP}

\begin{figure}[!t]
    \centering
    \includegraphics[width=\linewidth]{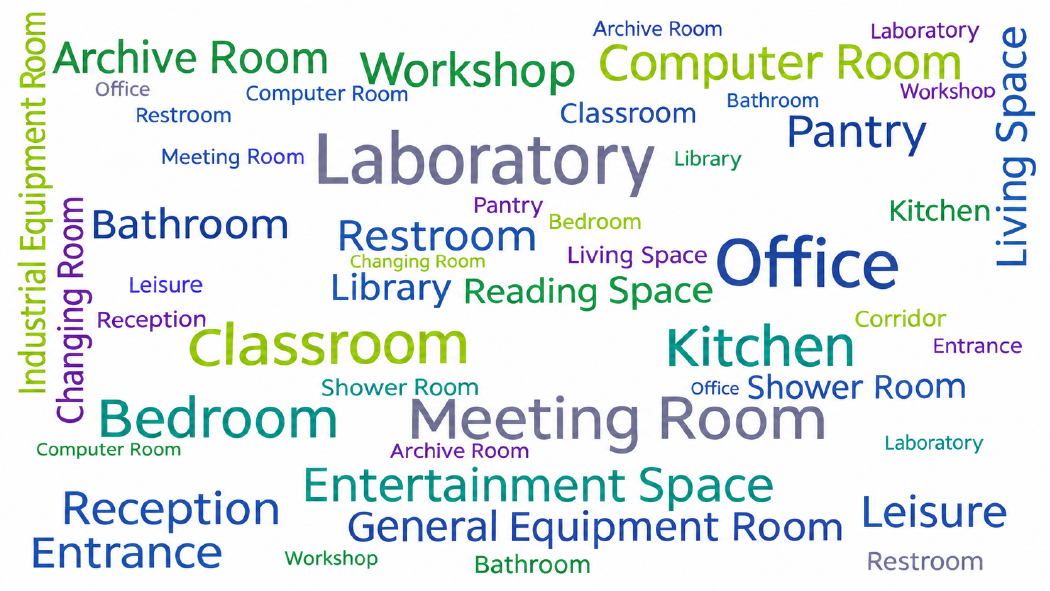}
    \caption{Scene types represented in the ScenePart-MP annotation inventory.}
    \label{fig:scenepart_scene_types}
\end{figure}

\begin{figure}[!t]
    \centering
    \includegraphics[width=\linewidth]{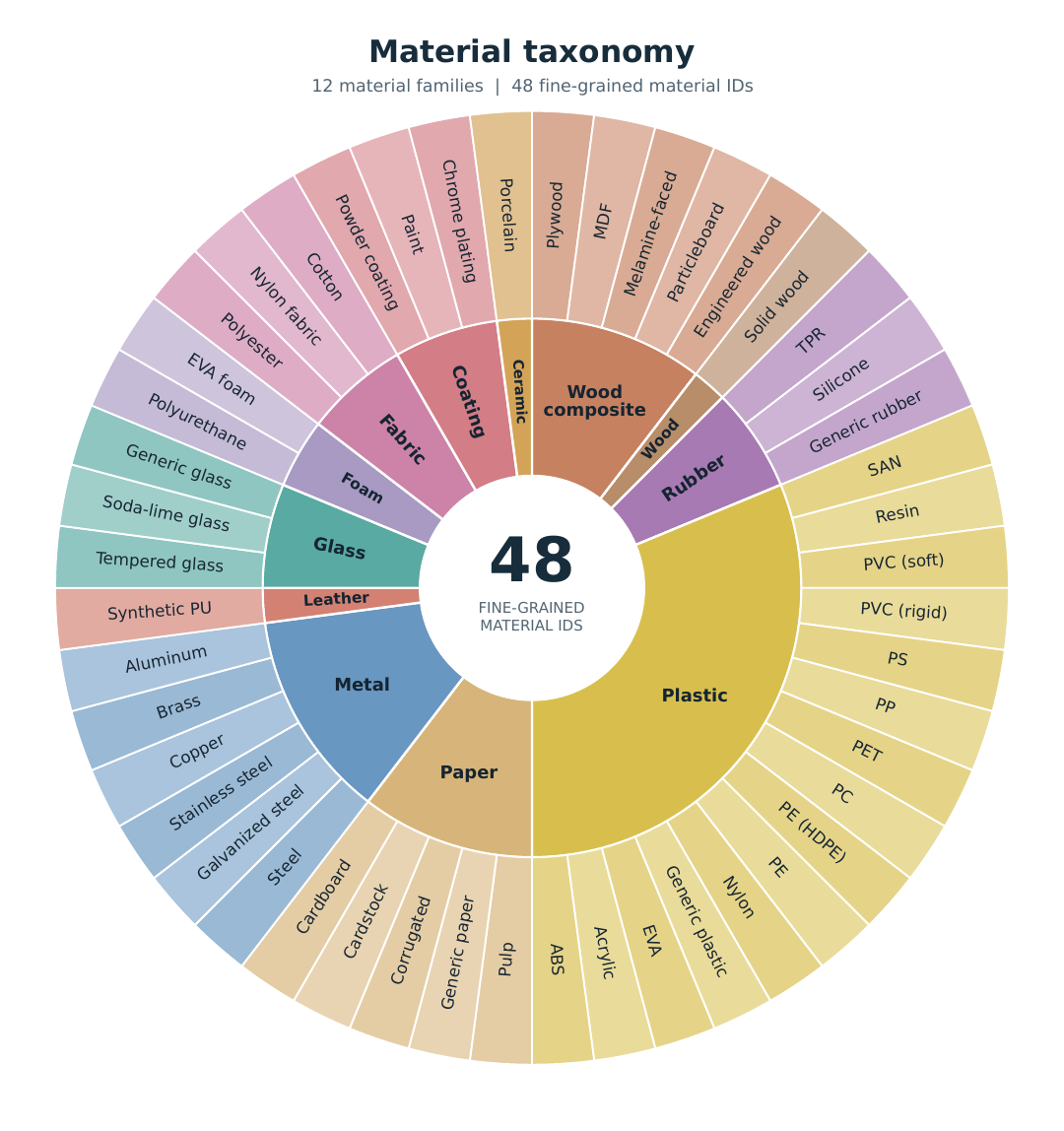}
    \caption{The ScenePart-MP material taxonomy, with 12 families and 48 fine-grained Material IDs.}
    \label{fig:scenepart_material_taxonomy}
\end{figure}

We construct ScenePart-MP from the real indoor scenes of ScanNet++~\cite{scannetpp2023}. We manually review objects and annotate their part materials, establishing links between objects, parts, and materials. The annotation inventory contains 42 scenes, 1,742 object records, and 3,799 part-material description records. The material catalog contains 12 families and 48 fine-grained Material IDs. It also provides reference intervals for density, Young's modulus, and Poisson's ratio. Figures~\ref{fig:scenepart_scene_types} and~\ref{fig:scenepart_material_taxonomy} show the scene types and material taxonomy. Table~\ref{tab:dataset_comparison} compares ScenePart-MP with related datasets in scene understanding, material recognition, and physical-property modeling.

\begin{table}[t]
    \centering
    \caption{Comparison of ScenePart-MP with related datasets.}
    \label{tab:dataset_comparison}
    \footnotesize
    \setlength{\tabcolsep}{4pt}
    \renewcommand{\arraystretch}{1.2}

    \begin{tabular*}{\columnwidth}{@{\extracolsep{\fill}}lcccc@{}}
        \toprule
        Dataset &
        \shortstack{Real\\2D RGB} &
        \shortstack{Obj.--\\Part} &
        \shortstack{Fine Mat.\\ID} &
        $\rho/E/\nu$ \\
        \midrule
        OpenSurfaces~\cite{opensurfaces2013}
        & $\checkmark$ & $\times$ & $\times$ & $\times$ \\

        DMS~\cite{dms2022}
        & $\checkmark$ & $\times$ & $\times$ & $\times$ \\

        ScanNet++~\cite{scannetpp2023}
        & $\checkmark$ & $\times$ & $\times$ & $\times$ \\

        PhysXNet~\cite{physx3d2025}
        & $\times$ & $\checkmark$ & $\times$ & $\checkmark$ \\

        UniPhys-40K~\cite{uniphysgen2026}
        & $\times$ & $\checkmark$ & $\times$ & $\checkmark$ \\

        \midrule
        \textbf{ScenePart-MP (Ours)}
        & $\checkmark$ & $\checkmark$ & $\checkmark$ & $\checkmark$ \\
        \bottomrule
    \end{tabular*}

    \vspace{2pt}
    \begin{minipage}{\columnwidth}
        \scriptsize
        \noindent
        \textit{Note:}
        Real 2D RGB denotes captured RGB images of real-world scenes.
        Obj.--Part indicates explicit object-to-part associations.
        Fine Mat. ID refers to standardized fine-grained material
        identifiers associated with parts.
        $\rho/E/\nu$ denotes density, Young's modulus, and Poisson's
        ratio, respectively.
        $\checkmark$ indicates that the corresponding information
        is available, whereas $\times$ indicates that it is unavailable.
    \end{minipage}
\end{table}

\subsubsection{Data Split}

We split the 42-scene annotation inventory into 36 training, 3 validation, and 3 test scenes, as shown in Table~\ref{tab:scenepart_proposed_split}. For mass estimation, we use the existing ABO-500 split~\cite{abo2022}, with 300 training, 100 validation, and 100 test objects. During each training epoch, we select one of 30 candidate views per object. At test time, single-view methods use the fixed first view of each test object.

\begin{table}[t]
    \centering
    \caption{Proposed split of the 42 scenes in ScenePart-MP.}
    \label{tab:scenepart_proposed_split}

    \footnotesize
    \setlength{\tabcolsep}{2pt}
    \renewcommand{\arraystretch}{1.2}

    \begin{tabular*}{\columnwidth}{@{\extracolsep{\fill}}lrrr@{}}
        \toprule
        Split
        & Scenes
        & \shortstack{Object\\records}
        & \shortstack{Part-material\\records} \\
        \midrule
        Training   & 36 & 1,349 & 2,796 \\
        Validation & 3  & 152   & 420   \\
        Test       & 3  & 241   & 583   \\
        \midrule
        Total      & 42 & 1,742 & 3,799 \\
        \bottomrule
    \end{tabular*}
\end{table}

\subsection{Compared Methods}
For fixed-part material recognition, we compare our model with GPT-6 Sol, Claude Opus 5.5, Qwen3-VL-2B, Molmo2-8B, InternVL3.5-2B, and MiniCPM-V-4.6. Each method receives the scene RGB image, a colored part map, and target localization. For scene-level recognition, we compare with Qwen3-VL-2B and LLaVA-OneVision. The supplied object and part lists are divided into object chunks, and their outputs are merged for each frame.

For mass estimation, we compare with NeRF2Physics~\cite{nerf2physics2024}, PUGS~\cite{pugs2025}, LLaVA-OneVision-7B, Image2Mass~\cite{image2mass2017}, and Qwen3VL+Mass. NeRF2Physics and PUGS use multiple views, while Image2Mass uses a single view and 3D dimensions. The remaining methods use a single view. Qwen3VL+Mass and our mass model use the same ABO training data but have different initializations.

\subsection{Evaluation Metrics}

For fixed-part recognition, we report Material ID accuracy and
family accuracy over all 635 target part-view records. Invalid
Material IDs count as incorrect. We also report fine-class macro
recall, which gives equal weight to each class present in the test
set. Part recall measures the proportion of supplied targets with
valid outputs:
\begin{equation}
\mathrm{Part\ Recall}
=
\frac{N_{\mathrm{covered}}}{N_{\mathrm{target}}},
\end{equation}
where $N_{\mathrm{target}}$ is the total number of target
part-view records. For fixed-part recognition,
$N_{\mathrm{covered}}$ counts targets with a parseable Material ID
in the catalog. Part recall measures output coverage, while the
accuracy metrics measure prediction correctness.

For scene-level recognition, the complete-frame rate uses 57 frames
as its denominator. Part recall and both material accuracies use all
635 target records. Here, $N_{\mathrm{covered}}$ counts targets
matched in accepted frame predictions. Frames that fail structural
or catalog-consistency checks contribute no accepted predictions,
but their targets remain in the denominator.

On PhysXNet, we use Part Macro-F1 to evaluate material-family
classification at the part level. For each ground-truth part, we
assign its ground-truth and predicted labels by majority voting
over its valid visible pixels. We then compute F1 for each
ground-truth family and average over the families present:
\begin{equation}
\mathrm{Part\ Macro\text{-}F1}
=
\frac{1}{|\mathcal{C}|}
\sum_{c\in\mathcal{C}}
\frac{2TP_c}{2TP_c+FP_c+FN_c},
\end{equation}
where $\mathcal{C}$ is the set of families present in the
ground-truth parts. $TP_c$, $FP_c$, and $FN_c$ are the part-level
true positives, false positives, and false negatives for family $c$,
respectively. This metric gives each family equal weight and
complements pixel-level Material mIoU.

For mass estimation, let $m_i>0$ and $\hat m_i>0$ denote the
ground-truth and predicted masses of object $i$, and let $N$ be the
number of test objects. We use four metrics:

\begin{equation}
\begin{aligned}
\mathrm{ADE} &= \frac{1}{N}\sum_{i=1}^{N}|\hat m_i-m_i|, \\
\mathrm{ALDE} &= \frac{1}{N}\sum_{i=1}^{N}\left|\ln\frac{\hat m_i}{m_i}\right|.
\end{aligned}
\end{equation}

\begin{equation}
\begin{aligned}
\mathrm{APE} &= \frac{1}{N}\sum_{i=1}^{N}\frac{|\hat m_i-m_i|}{m_i}, \\
\mathrm{MnRE} &= \frac{1}{N}\sum_{i=1}^{N}\min\left(\frac{\hat m_i}{m_i},\frac{m_i}{\hat m_i}\right).
\end{aligned}
\end{equation}

ADE is measured in kilograms, and APE is a dimensionless ratio. Lower values are better for ADE, ALDE, and APE; higher values are better for MnRE. We use raw, unclipped predictions. All six methods have 100 valid test predictions.

On PhysXNet, material metrics cover 392 mappable visible parts from 96 objects. Material mIoU is computed from a confusion matrix pooled over visible pixels, with equal weight for each ground-truth family. Part Macro-F1 uses majority voting within each ground-truth part and averages F1 over the ground-truth families. Physical-property errors use a shared valid region across 95 objects. Pixel errors are averaged within each object and then across objects. We report MAE for density and Poisson's ratio, and MAE in $\log_{10}(E/\mathrm{Pa})$ space for Young's modulus. The shared region also checks the validity of extended Poisson's ratio estimates from the adapted methods.

\subsection{Implementation Details}

We use Qwen3-VL-2B~\cite{qwen3vl2025} with separate QLoRA adapters for fixed-part and scene-level material recognition. Both use 4-bit NF4 quantization and BF16 computation. The LoRA rank is 16, the scaling parameter is 32, and dropout is 0.05. We train with token cross-entropy on target responses; prompt and padding tokens are excluded from the loss.

The scene-level model is trained on 303 original object chunks for 3 epochs at a learning rate of $1\times10^{-5}$. The fixed-part model uses 843 rows obtained by resampling 448 original records. It is trained for 5 epochs at $2\times10^{-5}$. Both use AdamW with a weight decay of 0.01, a cosine learning rate schedule, and a warm-up ratio of 0.1. The per-device batch size is 1, with 2 gradient accumulation steps for the scene-level model and 4 for the fixed-part model. The random seed is 42, and the maximum image pixel budget is 147,456. We select fixed-part checkpoint-212 from epoch 4 using validation Material ID accuracy.

The mass model is initialized from the scene-level adapter. Its mass head has dimensions $2048\rightarrow512\rightarrow1$ and dropout of 0.1. It predicts log mass, which is exponentiated to obtain kilograms. We use Smooth L1 loss with $\beta=0.5$. In Stage A, the backbone and material adapter are frozen, and the mass head is trained for 2 epochs at $1\times10^{-3}$. In Stage B, the language LoRA parameters and mass head are trained for 10 epochs at $1\times10^{-5}$ and $1\times10^{-4}$, respectively. Stage B also uses the 303 material training object chunks for replay, with a loss weight of 0.5.

Both stages use 4-bit NF4 and BF16 computation. The mass head and its loss use FP32; Stage B also converts nonquantized floating-point parameters to FP32 after k-bit preparation. Both stages use AdamW with a weight decay of 0.01, a gradient clipping norm of 1.0, and a random seed of 20261018. The per-device batch size is 1, with 1 and 2 gradient accumulation steps in Stages A and B, respectively. We select the Stage B epoch-10 checkpoint using validation log-mass MAE.

\section{Results and Analysis}
\label{sec:results}

We evaluate part-material recognition, single-view mass estimation,
and PhysXNet material and reference-property results.

\begin{figure*}[!t]
    \centering
    \includegraphics[width=0.8\textwidth]{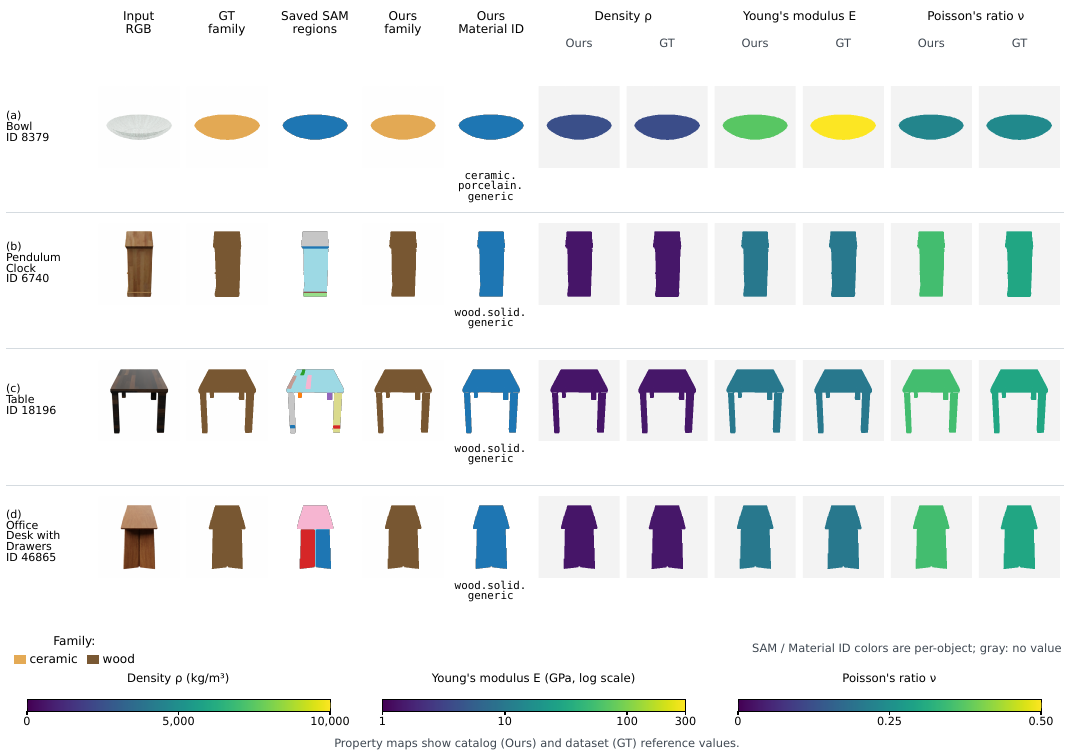}
    \caption{Four PhysXNet examples showing RGB images, ground-truth material families, saved SAM regions, predicted material families and IDs, and comparisons between catalog (Ours) and dataset (GT) reference properties ($\rho$, $E$, and $\nu$). SAM and Material ID colors are assigned per object.}
    \label{fig:physxnet_qualitative}
\end{figure*}

\begin{figure*}[!t]
    \centering
    \includegraphics[width=0.8\textwidth]{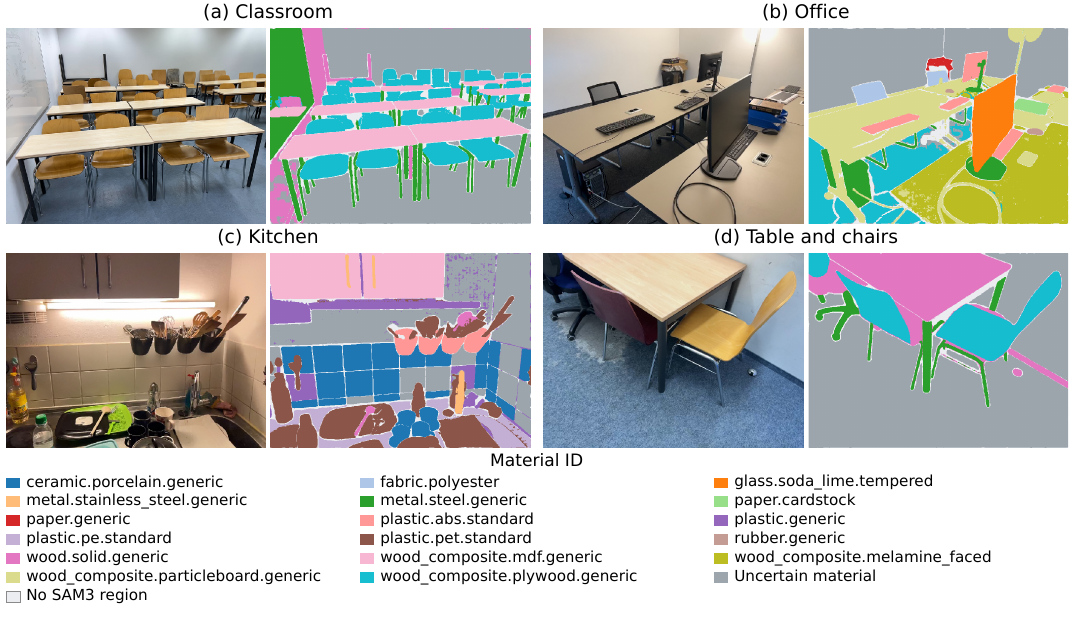}
    \caption{Four ScenePart-MP scenes. Each pair shows an RGB image
    (left) and proposed fine-grained Material IDs (right). The regions
    are SAM3 candidates. Material assignments combine existing
    annotation matches, same-scene priors, and model predictions; they
    require verification. Gray indicates uncertain materials, and
    light gray indicates regions without a SAM3 mask.}
    \label{fig:scenpart_material_qualitative}
\end{figure*}

\subsection{Material Recognition and Reference Properties}

\subsubsection{Material Recognition for Localized Parts}

\begin{table}[!htbp]
    \centering
   \caption{Fixed-part material recognition on 635 part-view records
from the three ScenePart-MP test scenes. GPT and Claude use APIs,
other baselines are zero-shot.}
    \label{tab:scannet_material}
    \footnotesize
    \setlength{\tabcolsep}{15.07pt}
    \resizebox{\linewidth}{!}{%
    \begin{tabular}{@{}lccc@{}}
        \toprule
        Model
        & \shortstack{Part\\recall $\uparrow$}
        & \shortstack{Material\\ID $\uparrow$}
        & Family $\uparrow$ \\
        \midrule
        GPT-6 Sol & 99.84 & 45.20 & 69.61 \\
        \addlinespace[2pt]
        Claude Opus 5.5 & 96.38 & 47.72 & 66.93 \\
        \addlinespace[2pt]
        Qwen3-VL-2B & 98.11 & 17.17 & 32.13 \\
        \addlinespace[2pt]
        Molmo2-8B & \textbf{100.00} & 9.45 & 50.87 \\
        \addlinespace[2pt]
        InternVL3.5-2B & 18.11 & 10.08 & 15.12 \\
        \addlinespace[2pt]
        MiniCPM-V-4.6 & 6.30 & 1.42 & 4.25 \\
        \addlinespace[2pt]
        Ours & 99.84 & \textbf{50.71} & \textbf{73.07} \\
        \bottomrule
    \end{tabular}%
    }
\end{table}

Given a scene image, part map, and target localization, our model
achieves 50.71\% Material ID and 73.07\% family accuracy
(Table~\ref{tab:scannet_material}). These exceed zero-shot
Qwen3-VL-2B by 33.54 and 40.94 percentage points, respectively.
Our Material ID accuracy is higher than GPT-6 Sol (45.20\%) and
Claude Opus 5.5 (47.72\%).

\subsubsection{Scene-Level Material Recognition}

\begin{table}[!htbp]
    \centering
    \caption{Scene-level material recognition with supplied object and
part information on the three ScenePart-MP test scenes.}
    \label{tab:scannet_scene}
    \footnotesize
    \setlength{\tabcolsep}{14.15pt}
    \resizebox{\linewidth}{!}{%
    \begin{tabular}{@{}lccc@{}}
        \toprule
        Model
        & \shortstack{Part\\recall $\uparrow$}
        & \shortstack{Material\\ID $\uparrow$}
        & Family $\uparrow$ \\
        \midrule
        Qwen3-VL-2B & 13.07 & 3.62 & 8.50 \\
        \addlinespace[2pt]
        LLaVA-OneVision & 13.07 & 2.05 & 8.03 \\
        \addlinespace[2pt]
        Ours & \textbf{100.00} & \textbf{38.90} & \textbf{80.00} \\
        \bottomrule
    \end{tabular}%
    }
\end{table}

With supplied object and part structures, our scene-level model
merges object-chunk outputs and covers all 635 targets
(Table~\ref{tab:scannet_scene}). Its Material ID and family accuracies
are 38.90\% and 80.00\%, versus 3.62\% and 8.50\% for Qwen3-VL-2B
and 2.05\% and 8.03\% for LLaVA-OneVision, both zero-shot.

\subsubsection{PhysXNet Materials and Catalog Properties}

\begin{table}[!htbp]
    \centering
    \caption{PhysXNet visible-surface material and reference-property
    results. Material metrics: 96 objects/392 visible parts; property
    metrics: the common valid region across 95 objects. S/M:
    single/multi-view; --: no native Poisson's ratio reported.}
    \label{tab:physxnet}

    \footnotesize
    \setlength{\tabcolsep}{1.96pt}
    \resizebox{\linewidth}{!}{%
    \begin{tabular}{@{}lcrrrrr@{}}
        \toprule
        Method
        & Input
        & \shortstack{Material\\mIoU\\$\uparrow$}
        & \shortstack{Part\\Macro-F1\\$\uparrow$}
        & \shortstack{Density\\MAE\\(kg/m$^3$)\\$\downarrow$}
        & \shortstack{$\log_{10}($\\$E/\mathrm{Pa})$\\MAE\\$\downarrow$}
        & \shortstack{$\nu$\\MAE\\$\downarrow$} \\
        \midrule
        NeRF2Physics
        & M & 0.0899 & 0.2379 & 1855.8820 & 0.9972 & -- \\
        \addlinespace[2pt]
        PUGS
        & M & 0.0820 & 0.2148 & \textbf{1850.1075} & 0.9962 & -- \\
        \addlinespace[2pt]
        \shortstack[l]{Qwen3VL\\+Mass}
        & S & 0.0599 & 0.1497 & 2513.4212 & 0.9639 & 0.0706 \\
        \addlinespace[2pt]
        Ours
        & S & \textbf{0.1503} & \textbf{0.2754} & 2031.0237
        & \textbf{0.8475} & \textbf{0.0616} \\
        \bottomrule
    \end{tabular}%
    }
\end{table}

Our method achieves material mIoU of 0.1503 and Part Macro-F1 of
0.2754 (Table~\ref{tab:physxnet}). The MAEs for log-scale Young's
modulus and Poisson's ratio are 0.8475 and 0.0616. Our density MAE
(2031.0237~kg/m$^3$) is higher than that of PUGS
(1850.1075~kg/m$^3$). NeRF2Physics and PUGS use adapted pipelines
with shared Qwen-generated candidates. Ours and Qwen3VL+Mass obtain
reference properties from a catalog.

\subsubsection{Ablation Study}
\label{sec:input_ablation}

\begin{table}[!htbp]
    \centering
    \caption{Frozen-model input ablation on 69 validation records
    (\%). Macro recall averages over 13 Material IDs; bold marks the
    best displayed result.}
    \label{tab:input_ablation}

    \footnotesize
    \setlength{\tabcolsep}{4pt}
    \resizebox{\linewidth}{!}{%
    \begin{tabular}{@{}lccc@{}}
        \toprule
        Input condition
        & \shortstack{Material ID\\accuracy $\uparrow$}
        & \shortstack{Family\\accuracy $\uparrow$}
        & \shortstack{Fine-class\\macro recall $\uparrow$} \\
        \midrule
        Original input
        & \textbf{42.03} & 82.61 & \textbf{29.69} \\
        \addlinespace[2pt]
        Target-only part map
        & 37.68 & \textbf{84.06} & 24.59 \\
        \addlinespace[2pt]
        Remove part-name fields
        & 23.19 & 44.93 & 10.31 \\
        \addlinespace[2pt]
        Target shift (2\%)
        & 40.58 & 79.71 & 26.69 \\
        \addlinespace[2pt]
        Target shift (10\%)
        & 40.58 & 81.16 & 27.74 \\
        \bottomrule
    \end{tabular}%
    }
\end{table}
We test frozen checkpoint-212 on 69 validation records using the same
RGB images and catalog (Table~\ref{tab:input_ablation}). We retain
only the target region in the part map, remove \texttt{part\_name}
and \texttt{part\_mask\_path}, or shift the target region right by
2\% or 10\% of its bounding-box width. Shifts are rounded to the
nearest pixel, with a minimum of one pixel. Removing both fields
reduces Material ID accuracy from 42.03\% to 23.19\% and family
accuracy from 82.61\% to 44.93\%. The target-only map yields
37.68\% and 84.06\%, respectively. These validation records were
also used for checkpoint selection.

\subsubsection{Qualitative Results}
\label{sec:qualitative_results}

The predicted families agree with the dataset labels within the
four-method common density-valid region for all four selected cases
(Fig.~\ref{fig:physxnet_qualitative}). The figure compares catalog
and dataset reference densities.

Figure~\ref{fig:scenpart_material_qualitative} shows four
ScenePart-MP scenes alongside proposed fine-grained material maps.
The assignments combine existing annotation matches, same-scene
priors, and model predictions.

\subsection{Object Mass Estimation}

\begin{table}[!htbp]
    \centering
    \caption{ABO-500 Test100 mass estimates (100/100 valid,
    unclipped). S/M: single/multi-view; S+3D: single view with
    3D dimensions. Supervision differs.}
    \label{tab:abo_mass}

    \footnotesize
    \setlength{\tabcolsep}{3.31pt}
    \resizebox{\linewidth}{!}{%
    \begin{tabular}{@{}lcrrrr@{}}
        \toprule
        Method
        & Input
        & \shortstack{ADE\\(kg) $\downarrow$}
        & \shortstack{ALDE\\$\downarrow$}
        & \shortstack{APE ratio\\$\downarrow$}
        & \shortstack{MnRE\\$\uparrow$} \\
        \midrule
        NeRF2Physics & M & 9.8705 & 0.7787 & 1.1479 & 0.5511 \\
        \addlinespace[2pt]
        PUGS & M & 24.5413 & 1.4849 & 5.2949 & 0.3340 \\
        \addlinespace[2pt]
        LLaVA-OneVision-7B & S & 13.6519 & 1.9995 & 0.8991 & 0.2704 \\
        \addlinespace[2pt]
        Image2Mass & S+3D & 12.6390 & 1.6488 & \textbf{0.8826} & 0.3762 \\
        \addlinespace[2pt]
        Qwen3VL+Mass & S & 6.5235 & 0.6984 & 1.3167 & 0.5635 \\
        \addlinespace[2pt]
        Ours & S & \textbf{5.2776} & \textbf{0.5832} & 0.9681 & \textbf{0.6226} \\
        \bottomrule
    \end{tabular}%
    }
\end{table}
On ABO-500 Test100, our model has the lowest ADE (5.2776~kg) and
ALDE (0.5832), and the highest MnRE (0.6226) among the listed
methods (Table~\ref{tab:abo_mass}).

\section{Limitations and Future Work}
\label{sec:limitations}

Single-view mass estimation is susceptible to the influence of occlusion, scale, and unobserved structures. Its robustness and cross-scenario generalization still require further research.

\section{Conclusion}
\label{sec:conclusion}

We focus on fine-grained component-level material recognition and whole-object mass estimation from single-view images. We have constructed a real-scene dataset that includes material annotations and reference physical properties. We identify the component materials from the input single image and output the reference properties as well as estimate the object mass. The experiments evaluated these two tasks on multiple datasets according to their respective protocols.
% 从新的一页开始显示参考文献
\clearpage
\bibliographystyle{IEEEtran}
\bibliography{references}

\end{document}